\documentclass[lettersize,journal]{IEEEtran}
\usepackage{cite}
\usepackage{amsmath,amsfonts}
\usepackage{epsfig}
\usepackage{graphicx}
\usepackage{subfigure}
\usepackage{multirow}
\usepackage{color}
\usepackage{changepage}
\usepackage{times}
\usepackage{textcomp}
\usepackage{float}
\usepackage{amssymb}
\usepackage{multirow}
\usepackage{bbding}
\usepackage{booktabs}
\usepackage{algorithm}
\usepackage{algpseudocode}
\usepackage[caption=false,font=normalsize,labelfont=sf,textfont=sf]{subfig}
\usepackage{verbatim}
\usepackage{dsfont}
\usepackage{amssymb}
\usepackage{stfloats}

\begin{document}
\title{Make blind image quality assessment versatile via learning text-general prompts  and dataset-specific prototypes}
\author{Hui~Wang, Ziyuan~Yang, Yi~Zhang,~\IEEEmembership{Senior Member,~IEEE},

\thanks{\emph{Corresponding authors: Yi Zhang}}
\thanks{Hui Wang and Ziyuan Yang are with the College of Computer Science, Sichuan University, Chengdu 610065, China (e-mail: whmzfc@gmail.com; cziyuanyang@gmail.com).}
\thanks{Yi Zhang is with the School of Cyber Science and Engineering, Sichuan University, Chengdu 610065, China (e-mail: yzhang@scu.edu.cn)}

}

\maketitle
\begin{abstract}
To advance versatile Blind Image Quality Assessment (BIQA) methods, researchers strive to emulate the perception mechanisms of the Human Visual System (HVS). Recent learning-based BIQA approaches use pre-trained vision-language models, like CLIP, employing their visual and text encoders to extract sensory stimulus and IQA-relevant information. However, the diverse content and distortion characteristics across various IQA datasets pose challenges, often necessitating extra annotations, exhibiting high prompt sensitivity, and suffering from dataset bias. This paper proposes a novel CLIP-based IQA metric to address these issues by incorporating a learnable antonym prompt pair and dataset-specific prototypes for image quality assessment. The learnable antonym prompt pair is refined through a versatile auxiliary task, and the dataset-specific prototypes are acquired by solving a proxy classification task tailored for each dataset. 
Notably, our method achieves competitive performance on synthetic and authentic distortion IQA datasets without requiring additional annotations or meticulously crafted prompts. Experimental results demonstrate that it achieves state-of-the-art~(SOTA) performance in cross-dataset experiments, especially when crossing synthetic and authentic IQA datasets.\footnote{The codes of this work will be made publicly available.}
\end{abstract}
\IEEEpeerreviewmaketitle

\begin{figure}[!t]
\center
\small
\includegraphics[width=0.95\linewidth]{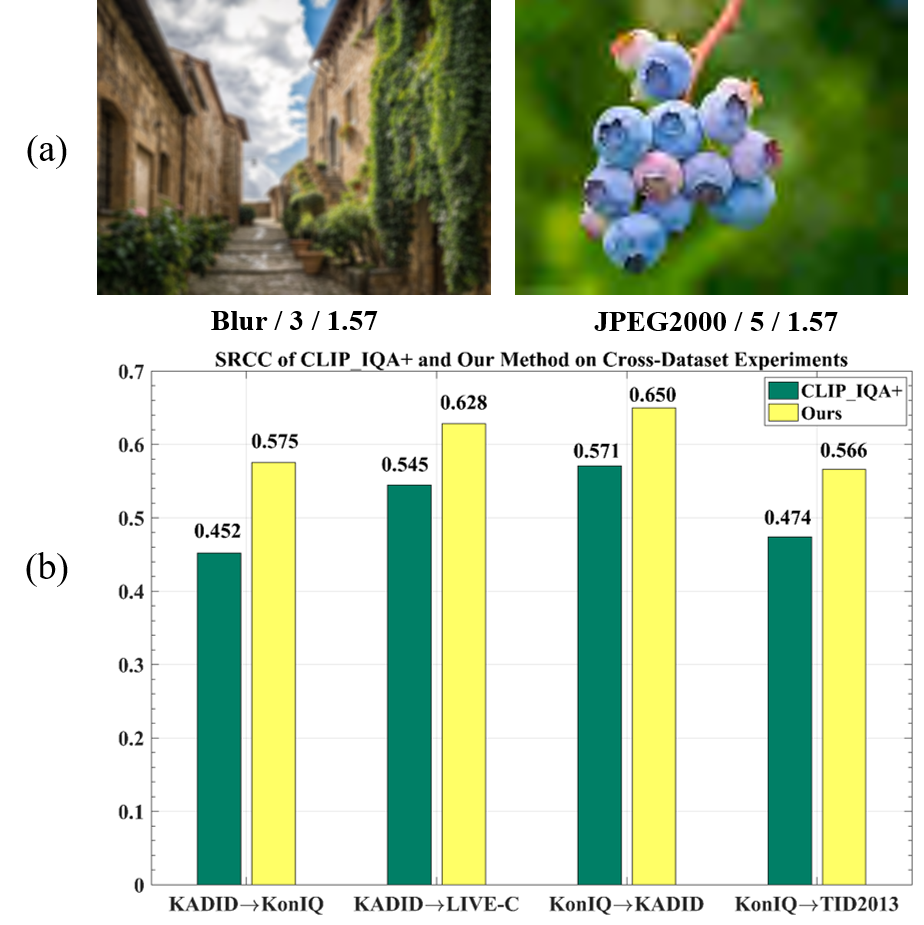}
\caption{Motivation. Panel (a) displays two distorted images from the KADID-10K dataset, with their distortion types, levels, and ground-truth (GT) quality scores listed below. Despite differences in image content, distortion types, and levels, humans exhibit similar quality perceptions, as indicated by the GT quality scores. This suggests that typical auxiliary tasks, such as scenes and distortion classification, may not directly relate to IQA, which potentially leads to suboptimal results. Panel (b) compares the performance of CLIP-IQA$^{+}$ and our method in cross-dataset experiments. With our proposed proxy tasks, our method shows strong generalization ability.  This indicates that solely fine-tuning pre-trained models to predict GT quality scores may result in dataset-biased models.}
\label{fig:1}
\vspace{-20pt}
\end{figure}

\section{Introduction}

\label{sec:intro}
\IEEEPARstart{I}mage Quality Assessment (IQA) aims to measure the perceptual quality of images as perceived by humans. Subjective IQA is the most accurate way for image quality evaluation and is widely utilized to build IQA datasets. However, subjective IQA is time-consuming, labor-intensive, and susceptible to personal bias, making it challenging to apply in practical settings. Consequently, it is of great importance to develop objective IQA methods that automatically evaluate image quality. Based on the requirement for pristine reference images, objective IQA is categorized as Full-Reference (FR) IQA\cite{zhang2012comprehensive,tang2018full}, Reduced-Reference (RR) IQA\cite{rehman2012reduced,golestaneh2016reduced}, and No-Reference (NR) IQA\cite{yao2022learning,kang2014convolutional}. As high-quality reference images are often unavailable in real-world scenarios, NR-IQA, also known as Blind IQA (BIQA), is more suitable for practical applications.

Due to the powerful feature extraction capacities of deep neural networks (DNNs), many BIQA methods\cite{zhang2018blind,Su_2020_CVPR,wang2023blind,sun2023graphiqa,zhu2020metaiqa,ke2021musiq,wang2025ppd,wang2026cpl} have boosted quality evaluation performance by incorporating DNNs. These DNNs-based methods typically utilize a pre-trained backbone like ResNet\cite{he2016deep} or Vision Transformer (ViT)\cite{dosovitskiy2020vit} to extract features from input images, and then apply a prediction head to generate quality scores. However, these methods extract features in a bottom-up manner and ignore visual-experience-related information from the human vision system (HVS) obtained via a top-down manner. Such methods do not align with the perception mechanism of the HVS, as reported in\cite{summerfield2008neural,friston2003dynamic}. The HVS perception mechanism suggests that perception emerges from the synergy of both bottom-up and top-down information\cite{summerfield2008neural}. Additionally, specific prior information relevant to a perceptual task facilitates the generation and representation of conditional expectations for sensory information \cite{friston2003dynamic}. In IQA tasks, bottom-up information refers to features of direct stimuli received by the HVS from input images. Extracting image features using DNNs replicates this bottom-up process. Top-down information, on the other hand, reflects visual experiences related to received stimuli and should be extracted via BIQA tasks directly tied to human visual experience. The gap between the visual experience provided by stimuli and the ideal visual experience expectation shapes the final quality perception. 

By training on large amounts of image-text pairs, the Contrastive Language-Image Pre-training (CLIP) model\cite{radford2021learning} demonstrates exceptional capability in building semantic relationships between texts and visual entities without explicit training\cite{wang2023exploring,patashnik2021styleclip,Gu2021OpenvocabularyOD}. Researchers hypothesize that CLIP can understand human language descriptions and adapt its prior knowledge to downstream tasks using prompts\cite{zhou2022learning,yuan2021florence,furst2022cloob,lin2023match}. In recent years, researchers have introduced CLIP for BIQA tasks\cite{wang2023exploring,zhang2023blind,yu2024sf,peng2024aigc}. These methods employ well-crafted prompts and auxiliary tasks, such as scene classification, distortion level assessment, and distortion type classification, to gather prior visual-experience-related information. Despite their promising performance, current learning-based BIQA methods still face three main challenges: (1) common auxiliary tasks do not directly address the root causes of quality perception\cite{wang2023blind,chen2024topiq,li2018has} and require time-consuming additional annotations; (2) CLIP is sensitive to prompting wording, with slight changes significantly affecting performance\cite{wang2023exploring,zhou2022learning}; (3) the diversity in image content and distortions across IQA datasets result in dataset-specific prior information, leading to dataset-biased BIQA models with limited generalization ability (See Figure 1).

To address these issues, we propose a novel CLIP-based method that learns versatile visual-experience-related information without requiring additional annotations or specially crafted prompts. To achieve this, we utilize a versatile classification task directly related to BIQA to optimize a learnable antonym prompt pair. Proxy labels for the task are assigned based on the ground-truth (GT) scores of input images. The learned antonym text features, referred to as prior visual-experience-related information, enable coarse quality judgments, similar to how humans evaluate the image quality \cite{pan2023pmt}. Extensive experiments demonstrate that our method not only achieves competitive performance compared to state-of-the-art~(SOTA) BIQA methods but also surpasses them in generalization ability across datasets and distortions.
The contributions of this paper are summarized as follows:
\begin{itemize}
    \item [$\bullet$] We propose a versatile IQA-centric proxy task in cooperation with prompt engineering to learn general visual-experience-related information, eliminating the need for crafted prompts and additional annotations on scenes or distortions, thereby enhancing applicability in real-world scenarios.  
    \item [$\bullet$] To better adapt general visual experience features (VEFs) to specific IQA datasets, we introduce prototype learning to create dataset-specific prototypes. These prototypes combine VEFs with data-specific features to form final quality features and enable effective operation on individual IQA datasets.
    \item [$\bullet$] Our experiments demonstrate that our method achieves competitive performance on both synthetic and authentic distortion IQA datasets, achieving SOTA performance in cross-dataset experiments, particularly when bridging synthetic and authentic datasets. Our method presents a promising direction for the versatile BIQA. 
\end{itemize}

\section{Related Works}
\label{rw}
According to the use of CLIP, we categorize learning-based BIQA into CLIP-free methods\cite{zhu2020metaiqa,wang2023blind,ke2021musiq,madhusudana2022image,sun2023graphiqa,Su_2020_CVPR,chen2024topiq,saha2023re} and CLIP-based methods\cite{wang2023exploring,zhang2023blind,yu2024sf,peng2024aigc}.
\subsection{CLIP-free BIQA}
CLIP-free BIQA methods typically acquire quality-oriented representation by fine-tuning pre-trained backbones. Zhu $et$ $al.$\cite{zhu2020metaiqa} proposed the metaIQA model, which learns meta-knowledge shared across various distortions and fine-tunes this meta-model on specific IQA datasets. Su $et$ $al.$\cite{Su_2020_CVPR} employed a hyper-network, adjusted by high-level semantics from pre-trained features, as a prediction head to regress the features into quality scores. Ke $et$ $al.$ \cite{ke2021musiq} introduced MUSIQ, a multi-scale Transformer designed to accommodate varying sizes and aspect ratios of input distorted images. 
In\cite{madhusudana2022image}, Madhusudana $et$ $al.$ trained an IQA model, CONTRIQUE, in a self-supervised manner using contrastive learning to predict distortion types and degrees from an unlabeled image dataset with synthetic and real distortions. During the evaluation, the CONTRIQUE model was frozen, and its output features were regressed into quality scores. Sun $et$ $al.$\cite{sun2023graphiqa} employed a graph network to predict distortion types and levels during pre-training, with only the prediction head parameters updated during fine-tuning. Wang $et$ $al.$\cite{wang2023blind} proposed an end-to-end BIQA model called DREAM, which posits that the response features of image contents to distortions are the fundamental cause of quality perception. 
Saha $et$ $al.$\cite{saha2023re} utilized two encoders to extract low-level and high-level features unsupervisedly during pre-training. Similar to\cite{madhusudana2022image,sun2023graphiqa}, only the parameters of the prediction head are updated during evaluation. Like\cite{Su_2020_CVPR}, Chen $et$ $al.$\cite{chen2024topiq} proposed a top-down approach called TOPIQ, which leverages high-level semantics to guide the IQA network toward semantically important local distortion regions. Although these methods have achieved promising performance on individual IQA datasets, the diversity across different IQA datasets may limit their generalization ability.

\subsection{CLIP-based BIQA}
CLIP-based BIQA methods aim to capture prior information for BIQA tasks through text prompts describing image quality. Wang $et$ $al.$\cite{wang2023exploring} proposed CLIP-IQA, which uses an antonym prompt pair as input to the text encoder of the pre-trained CLIP model to capture BIQA-relevant prior information. By introducing the CoOp strategy \cite{zhou2022learning}, the improved version, CLIP-IQA$^{+}$, demonstrated promising performance. In LIQE\cite{zhang2023blind}, Zhang $et$ $al.$ utilized CLIP to handle multiple BIQA-related tasks, including scene classification, distortion type, and distortion level assessment. Unlike CLIP-IQA, LIQE allowed the text and image encoder parameters to remain unfrozen during training. Yu $et$ $al.$\cite{yu2024sf} combined a multi-layer feature extractor with CLIP in their SF-IQA model to extract quality-related features and measure image-text similarity, which was then used to assess the quality of Artificial Intelligence Generated Images (AIGIs). Similarly, Peng $et$ $al.$\cite{peng2024aigc} attempted to map the relationship between output features of CLIP's text and image encoders and the predicted quality scores of AIGIs. These methods have expanded CLIP applications in BIQA. However, many of these tasks require additional annotations, which are time-consuming and labor-intensive, and CLIP remains highly sensitive to prompt wording. These limitations restrict the flexibility of applying CLIP in BIQA. 
\begin{figure*}[!t]
\vspace{0.07cm}
\center
\small
\includegraphics[width=0.95\linewidth]{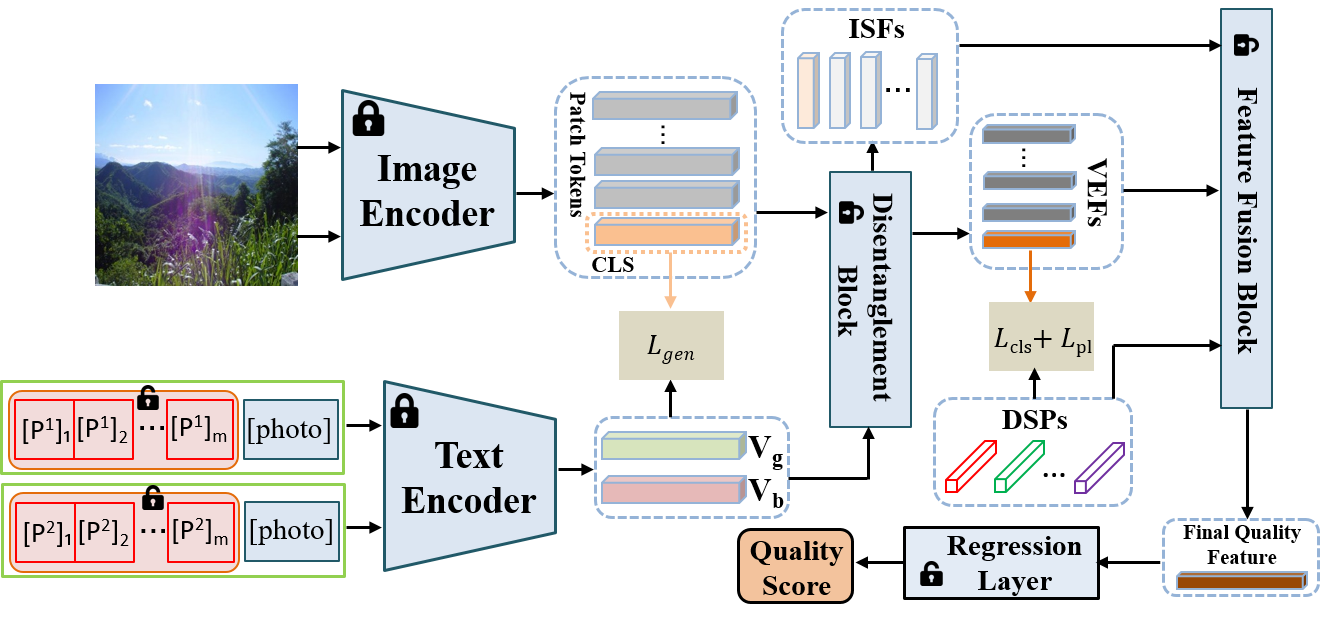}
\caption{The framework of the proposed method. The image and text encoders of the pre-trained CLIP are utilized to extract image and text prompt features. The learnable antonym prompt pair is optimized by a versatile classification task. Aided by the learned prompts pair, image features are disentangled into ISFs and VEFs. The VEFs are then employed to learn a set of DSPs by solving a dataset-specific proxy classification task. A feature fusion block composed of three modified self-attention modules aggregates the ISFs, VEFs, and DSPs into a final quality representation. Finally, the quality scores are predicted by a multilayer perceptron (MLP).}
\label{fig:2}
\vspace{-15pt}
\end{figure*}
\section{The Proposed Method}
In this section, we elaborate on the proposed method, as outlined in Figure 2. The frozen image and text encoders of the pre-trained CLIP extract image and text prompt features. A learnable antonym prompt pair is used to represent “$good$ $photo$” and “$bad$ $photo$”, similar to CLIP-IQA$^{+}$\cite{wang2023exploring}. Instead of optimizing prompts by predicting GT quality scores, a simple classification task is employed to update the learnable prompts (Subsection 3.1). Next, aided by the text features, an orthogonal decomposition block disentangles image features into image-specific features (ISFs) and VEFs (Subsection 3.2). The VEFs and a dataset-specific proxy classification task are then used to learn dataset-specific quality prototypes (DSPs) through prototype learning (Subsection 3.3). Subsequently, standard and modified self-attention modules form a fusion block, which combines ISFs, VEFs, and DSPs to generate the final quality features (Subsection 3.4). Finally, a multilayer perceptron (MLP) is employed to predict the final quality scores (Subsection 3.5).


\subsection{Prompts Optimization}
Inspired by CLIP-IQA$^{+}$\cite{wang2023exploring}, we introduce the CoOp framework\cite{zhou2022learning}, which uses learnable vectors to adapt prompts for specific tasks, enabling the learning of an antonym prompt pair for the BIQA task. As noted in\cite{pan2023pmt}, human learning follows the law from easy to hard. Humans can easily make a coarse quality estimation of an image but struggle to predict an exact score for image quality. Directly optimizing the learnable prompts via a complex regression task may lead to an over-fitted and dataset-biased model. To mitigate this, we propose a simpler proxy classification task to guide optimization. Specifically, we first normalize the GT quality scores to [0,1] to ensure consistency across different datasets. Then, we divide this range into two intervals, [0,0.5) and [0.5,1], assigning a proxy label to each. Finally, we optimize learnable vectors using this simpler classification task. The antonym prompt pair given to the text encoder is defined as:
\begin{equation}
    \begin{cases}
       [P^1]_1[P^1]_2\dots[P^1]_m[photo] \\
       [P^2]_1[P^2]_2\dots[P^2]_m[photo]
    \end{cases},
\label{eq:1}
\end{equation}
where $m$ denotes the number of learnable vectors. The dimension of each vector is the same as word embedding in the text encoder. The outputs of the prompt pair, $\mathbf{v}_b\in \mathbb{R}^{d} $ and $\mathbf{v}_g \in \mathbb{R}^{d}$, represents the metrics for the ranges [0,0.5) and [0.5,1], respectively. Given an image $x^i$ as input to the image encoder, we obtain its visual features $\mathbf{T}^i = \left[\mathbf{cls}^i, \mathbf{t}_1^i,\dots, \mathbf{t}_M^i\right]\in \mathbb{R}^{(M+1)\times d}$. The cosine similarity between $\mathbf{cls}^i$ and each range metric is computed as $s^i_g= \operatorname{Sim}(\mathbf{cls}^i,\mathbf{v}_g)$ and $s^i_b= \operatorname{Sim}(\mathbf{cls}^i,\mathbf{v}_b)$,
where $\operatorname{Sim}$ indicates the cosine similarity function. The probability of $x^i$ belonging to each specific interval is computed using the Softmax function as follows:
\begin{equation}
    \begin{cases}
       \hat{\gamma}^i_g= \frac{e^{{s}_g^i}}{e^{{s}_g^i}+e^{{s}_b^i}}    \\
       \hat{\gamma}^i_b= \frac{e^{{s}_b^i}}{e^{{s}_g^i}+e^{{s}_b^i}}
    \end{cases}.
\label{eq:2}
\end{equation}
To optimize the learnable vectors, we solve a binary classification task with cross-entropy loss $\ell_{gen_c}^i$:
\begin{equation}
     \ell_{gen_c}^i = - \frac{1}{2}(\gamma_g^i\log\hat{\gamma}_g^i +\gamma_b^i\log\hat{\gamma}_b^i),
\label{eq:3}
\end{equation}
where $\gamma_g^i$ or $\gamma_b^i$ is set to 1 if the GT quality score of $x^i$ falls within the corresponding interval; otherwise, it is set to 0. The metric associated with the predicted interval is referred to as predicted metric $\mathbf{v}_{pre}$ for $x^i$. To pull $\mathbf{cls}^i$ closer to its corresponding metric, we define a metric loss $\ell_{gen_m}^i$ as follows:
\begin{equation}
   \ell_{gen_m}^i =  (\operatorname{Sim}\left(\mathbf{cls}^i, \mathbf{v}_{pre}\right)-1)^2.
\label{eq:4}
\end{equation}
The overall classification loss $\ell_{gen}^i$ is formulated as:
\begin{equation}
    \ell_{gen}^i = \ell_{gen_c}^i + \lambda_1\ell_{gen_m}^i,
\label{eq:5}
\end{equation}
where $\lambda_1$ balances the cross-entropy and metric losses. This simple binary classification task mimics the coarse quality judgment humans make when observing an image. This task is versatile and helps guide the optimization direction of the learnable vectors. 

\subsection{Disentanglement Block}
From Figure 1(a), we observe that although images are heavily smeared, we can still recognize image contents easily. This indicates that quality perception contains invariant features associated with image contents and variant features related to visual experiences. To avoid the disturbances of invariant features, we use an orthogonal decomposition block to disentangle the image features into ISFs and VEFs, which are orthogonal. The ISFs remain unaffected by distortions, while the VEFs represent visual experiences affected by distortions. A toy example to illustrate the orthogonal decomposition process is shown in Figure 3.
\begin{figure}[!t]

\vspace{0.07cm}
\center
\small
\includegraphics[width=0.4\linewidth]{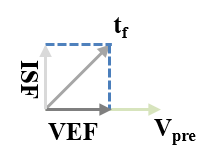}
\caption{A toy example of orthogonal decomposition. Given a token feature $\mathbf{t}_f$ and its predicted metric $\mathbf{V}_{pre}$ from Eq.(2), we define $\mathbf{v}_{pre}$ as one of the orthogonal bases of $\mathbf{t}_f$. The projection of $\mathbf{t}_f$ onto $\mathbf{v}_{pre}$ yields the VEF, while the projection onto the remaining orthogonal basis produces the ISF.}
\label{fig:3}
\vspace{-15pt}
\end{figure}
Given a token feature $\mathbf{t}^i_f$ and the predicted metric $\mathbf{v}_{pre}$ of $x^i$, the VEF and ISF of $\mathbf{t}^i_f$ are obtained as follows:
\begin{equation}
    \begin{cases}
        \mathbf{t}_{vef} = \frac{\|\mathbf{t}^i_f\|}{\|\mathbf{v}_{pre}\|}\operatorname{Sim}(\mathbf{t}^i_f,\mathbf{v}_{pre})\mathbf{v}_{pre} \\
        \\
        \mathbf{t}_{isf} = \mathbf{t}^i_f - \mathbf{t}_{vef}
    \end{cases}.
\label{eq:6}
\end{equation}

\subsection{Learning Data-Specific Prototypes}
The outputs of the disentanglement block are $\mathbf{T}_{vef}^i=[\mathbf{cls}^i_{vef},\mathbf{t}^i_{1_{vef}},\dots,\mathbf{t}^i_{M_{vef}}]\in \mathbb{R}^{(M+1)\times d}$ and $\mathbf{T}_{isf}^i=[\mathbf{cls}^i_{isf},\mathbf{t}^i_{1_{isf}},\dots,\mathbf{t}^i_{M_{isf}}]\in \mathbb{R}^{(M+1)\times d}$, which serves as the VEFs and ISFs, respectively. 
To tailor $\mathbf{T}_{vef}^i$ to a specific dataset, we employ prototype learning to address another proxy classification task, thereby learning a set of DSPs. Specifically, the range of GT quality scores is divided into $N$ sub-intervals. Let $[y_{min},y_{max}]$ represent the range of GT scores for a dataset, where $y_{min}$ and $y_{max}$ are the minimum and maximum GT scores, respectively. The DPSs are randomly initialized as $\mathbf{P}_{dsp}=\left[\mathbf{p}_0, \mathbf{p}_1,\dots, \mathbf{p}_{N-1}\right]\in \mathbb{R}^{N\times d}$. $\omega \in (\frac{y_{max}}{N},\frac{y_{max}}{N-1})$ denotes the interval length. To ensure enough samples in each sub-interval, we set $\omega=\frac{y_{max}}{N-0.1}$. For a sample $x^i$ with GT score $y_i$, the corresponding sub-interval is calculated as $c_i = \lfloor \frac{y_i}{\omega} \rfloor$,
where $c_i \in \{0,1,\dots,N-1\}$. The sub-interval index $c_i$ serves as the proxy label, and $\mathbf{p}_{c_i}$ is the quality prototype of $x^i$. Cosine similarity is then calculated between $\mathbf{cls}_{vef}^i$ and each quality prototype in $\mathbf{P}_{dsp}$. The similarity is denoted as $\mathbf{S}_0^i \in \mathbb{R}^{N}$ and calculated as:
\begin{equation}
    \mathbf{S}_0^i(j) = \operatorname{Sim}\left(\mathbf{cls}_{vef}^i, \mathbf{p}_j\right),
    \label{eq:8}
\end{equation}
where $j \in \{0,1,\dots,N-1\}$. The probability distribution $\mathbf{\hat{\rho}}^i = [\hat{\rho}_0^i, \hat{\rho}_1^i, \dots, \hat{\rho}_{N-1}^i] \in \mathbb{R}^{N}$ of $x^i$ belonging to each sub-interval can be obtained using a softmax function as follows:
\begin{equation}
    \mathbf{\hat{\rho}}^i_j = \frac{\exp\left(\mathbf{S}_0^i\left(j\right)\right)}{\sum_{r=0}^{N-1}\exp\left(\mathbf{S}_0^i\left(r\right)\right)}.
    \label{eq:9}
\end{equation}
The cross-entropy loss $\ell_{cls}^i$ for the classification task is defined as:
\begin{equation}
    \ell_{cls}^i = - \frac{1}{N}\sum_{j=0}^{N-1}\rho_j^i\log\hat{\rho}_j^i,
    \label{eq:10}
\end{equation}
where $\rho_j^i = 1$ if $j = c_i$, and $\rho_j^i = 0$ otherwise. To bring $\mathbf{cls}_{vef}^i$ closer to its corresponding quality prototype $\mathbf{p}_{c_i}$, we add a prototype loss $\ell_{pl}^i$ defined as:
\begin{equation}
    \ell_{pl}^i = (\operatorname{Sim}\left(\mathbf{cls}_{vef}^i, \mathbf{p}_{c_i}\right)-1)^2.
    \label{eq:11}
\end{equation}

\begin{table}[]
\vspace{-0.02cm}
\normalsize
\setlength{\abovecaptionskip}{-0.2cm}
\caption{ Number of reference images (Ref.), distorted images (Dist.), distortion types (Dist. Types), and the range of subjective scores in selected datasets.}
\fontsize{8pt}{11pt}\selectfont%
\renewcommand\arraystretch{1.30}
\begin{center}
\begin{tabular}{c|c|c|c|c}
\toprule[1.5pt]
Dataset & Ref. & Dist. & Dist. Types & Score Range \\
\toprule[1.5pt]
KADID-10K\cite{lin2019kadid} & 81 & 10125 & 25 & {[}1,5{]}   \\
TID2013\cite{ponomarenko2013color}  & 25 & 3000  & 24 & {[}0,9{]}   \\
LIVE-MD\cite{jayaraman2012objective}   & 15 & 450   & 5  & {[}0,100{]} \\
CSIQ\cite{larson2010most}     & 30 & 866   & 6  & {[}0,1{]}   \\
\toprule[1.5pt]
LIVE-C\cite{ghadiyaram2015massive}    & -  & 1162  & -  & {[}0,100{]} \\
KonIQ-10K\cite{8968750} & -  & 10073 & -  & {[}1,100{]}  \\
SPAQ\cite{fang2020perceptual} & - & 11125 & - & {[}0,100{]} \\
FLIVE\cite{ying2020patches} & - & 39810 & - & {[}0,100{]} \\
\toprule[1.5pt]
\end{tabular}
\end{center}
\label{tab:0}
\vspace{-20pt}
\end{table}

The overall classification loss $\ell_c^i$ is formulated as:
\begin{equation}
    \ell_c^i = \ell_{cls}^i + \lambda_2\ell_{pl}^i,
    \label{eq:12}
\end{equation}
where $\lambda_2$ serves as a hyper-parameter that balances the cross-entropy and the prototype losses. By optimizing with this loss function, we can learn the explicit DSP for each sub-interval, allowing $\mathbf{T}_{vef}^i$ to adapt to specific datasets.   
\subsection{Feature Fusion Block}
We apply a standard self-attention mechanism to aggregate the ISFs. Specifically, the $\mathbf{T}_{isf}^i=[\mathbf{cls}^i_{isf},\mathbf{t}^i_{1_{isf}},\dots,\mathbf{t}^i_{M_{isf}}]\in \mathbb{R}^{(M+1)\times d} $ is first projected into a query $\mathbf{Q}_{isf}^i = [\mathbf{q}_{0_{isf}}^i, \mathbf{q}_{1_{isf}}^i,\dots, \mathbf{q}_{M_{isf}}^i] \in \mathbb{R}^{(M+1) \times d^{\prime}}$, a key $\mathbf{K}_{isf}^i = [\mathbf{k}_{0_{isf}}^i, \mathbf{k}^i_{1_{isf}},\dots, \mathbf{k}^i_{M_{isf}}] \in \mathbb{R}^{(M+1) \times d^{\prime}}$ and a value $\mathbf{V}_{isf}^i = [\mathbf{v}_{0_{isf}}^i, \mathbf{v}_{1_{isf}}^i,\dots, \mathbf{v}_{M_{isf}}^i] \in \mathbb{R}^{(M+1) \times d^{\prime}}$ using three distinct linear layers. The self-attention is then calculated as:
\begin{equation}
    \mathbf{T}_{isf}^{i{\prime}} = \operatorname{MLP}_1(\operatorname{softmax}(\frac{\mathbf{Q}_{isf}^i{\mathbf{K}_{isf}^{iT}}}{\sqrt{d^{\prime}}})\mathbf{V}_{isf}^i)+\mathbf{T}_{isf}^i,
\label{qe:13}
\end{equation}
where $\mathbf{T}_{isf}^{i{\prime}}=[\mathbf{cls}^{i{\prime}}_{isf},\mathbf{t}^{i{\prime}}_{1_{isf}},\dots,\mathbf{t}^{i{\prime}}_{M_{isf}}]\in \mathbb{R}^{(M+1)\times d}$. This process is repeated three times in our method. Given the varying content of image patches, the quality of each patch is heterogeneous. To mitigate interference across patches, which can lead to inaccurate global quality representation, we leverage an adjacent matrix to refine the self-attention process for aggregating VEFs, as shown in Figure 4.
\begin{figure}[!t]
\vspace{0.07cm}
\center
\small
\includegraphics[width=0.9\linewidth]{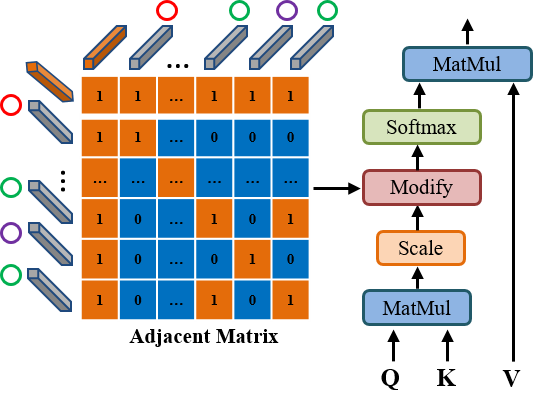}
\caption{The modified self-attention block. The CLS token connects to all tokens, while patch tokens sharing the same predicted proxy prototype label (represented as hollow circles with the same color) are connected to each other. The adjacent matrix severs as a mask, embedding patch connection relationship into the self-attention process.}
\label{fig:4}
\vspace{-15pt}
\end{figure}
To construct the adjacent matrix, we first calculate the cosine similarity between each VEF patch token and each DSP to form $\mathbf{S}^i= [\mathbf{S}_0^i, \mathbf{S}_1^i, \dots, \mathbf{S}_M^i] \in \mathbb{R}^{(M+1) \times N}$, as in Eq. (7). The predicted prototype label $h_m^i\in \{0,1,\dots, N-1\}$ for each patch token is then obtained, and an index vector $\mathbf{I}^i = \left[{h}_0^i, h_1^i,\dots, h_M^i\right] \in \mathbb{R}^{M+1}$ is defined. The adjacent matrix $\mathbf{A}^i \in \mathbb{R}^{(M+1) \times (M+1)}$, which denotes token connection relationships, is then defined as follows:
\begin{equation}
    \resizebox{.9\hsize}{!}{$\mathbf{A}^i(m, n)= \begin{cases} 1, & \text {if $m=0$  or $n=0$}  \\  \\ \begin{cases}
     1, & \text {if $\mathbf{I}^i(m) = \mathbf{I}^i(n)$}  \\ 0, & \text {if $\mathbf{I}^i(m) \neq \mathbf{I}^i(n)$}    
    \end{cases}, & \text{if $m\neq 0$  and $n\neq 0$ } \end{cases}$}.
\label{eq:14}
\end{equation}
 Next, we employ the DSPs to reformulate the VEFs as follows:
\begin{equation}
     \hat{\mathbf{T}}_{vef}^{i} = \operatorname{softmax}(\mathbf{S}^i)\mathbf{P}_{dsp}.
\label{eq:15}    
\end{equation}
Subsequently, three linear layers are applied to transform $\hat{\mathbf{T}}_{vef}^{i}=[\hat{\mathbf{cls}}^{i}_{vef},\hat{\mathbf{t}}^{i}_{1_{vef}},\dots,\hat{\mathbf{t}}^{i}_{M_{vef}}]\in \mathbb{R}^{(M+1)\times d}$ into query $\hat{\mathbf{Q}}_{vef}^{i}=[\hat{\mathbf{q}}_{0_{vef}}^{i},\hat{\mathbf{q}}^{i}_{1_{vef}},\dots,\hat{\mathbf{q}}^{i}_{M_{vef}}] \in \mathbb{R}^{(M+1) \times d^{\prime}}$, key $\hat{\mathbf{K}}_{vef}^{i}=[\hat{\mathbf{k}}_{0_{vef}}^{i},\hat{\mathbf{k}}^{i}_{1_{vef}},\dots,\hat{\mathbf{k}}^{i}_{M_{vef}}] \in \mathbb{R}^{(M+1) \times d^{\prime}}$, and value $\hat{\mathbf{V}}_{vef}^{i}=[\hat{\mathbf{v}}_{0_{vef}}^{i},\hat{\mathbf{v}}^{i}_{1_{vef}},\dots,\hat{\mathbf{v}}^{i}_{M_{vef}}] \in \mathbb{R}^{(M+1) \times d^{\prime}}$. The cosine similarity between $\hat{\mathbf{Q}}_{vef}^{i}$ and $\hat{\mathbf{K}}_{vef}^{i}$ is then computed as $\hat{\mathbf{S}}^{i{\prime}} = \operatorname{Sim}(\hat{\mathbf{Q}}_{vef}^{i},\hat{\mathbf{K}}_{vef}^{i}) \in \mathbb{R}^{(M+1) \times (M+1)}$. Guided by $\mathbf{A}^i$, the modified similarity matrix $\hat{\mathbf{S}}^{i}$ is formulated as:
\begin{equation}
    \hat{\mathbf{S}}^{i}(m, n)= \begin{cases}\hat{\mathbf{S}}^{i{\prime}}(m,n), & \text {if $\mathbf{A}^i(m,n)$ =1} \\ \eta, & \text {if $\mathbf{A}^i(m,n)$ =0} \end{cases},
    \label{eq:16}
\end{equation}
where $\eta$ is used to ensure that the value of $\hat{\mathbf{S}}^{i}$ approaches zero after softmax normalization where $\mathbf{A}^i(m,n)=0$. In this paper, $\eta = -9\times10^{15}$. Following the self-attention process, we obtain the final VEFs $\hat{\mathbf{T}}_{vef}^{i{\prime}}=[\hat{\mathbf{cls}}_{vef}^{i{\prime}},\hat{\mathbf{t}}^{i{\prime}}_{1_{vef}},\dots,\hat{\mathbf{t}}^{i{\prime}}_{M_{vef}}]\in \mathbb{R}^{(M+1)\times d}$, formulated as:
\begin{equation}
    \hat{\mathbf{T}}_{vef}^{i{\prime}} = \operatorname{MLP}_2(\operatorname{softmax}(\hat{\mathbf{S}}^{i})\hat{\mathbf{V}}_{vef}^i)+\hat{\mathbf{T}}_{vef}^i.
\label{qe:17}
\end{equation}
This process is repeated three times. Finally, the resulting quality feature $\mathbf{T}^i_{qua}$ is defined as:
\begin{equation}
    \mathbf{T}^i_{qua} = \mathbf{cls}^{i{\prime}}_{isf}+\hat{\mathbf{cls}}_{vef}^{i{\prime}}.
\label{Eq:18}
\end{equation}

\begin{table*}[!tp]
\setlength{\abovecaptionskip}{-0.2cm}
\vspace{-0.02cm}
\normalsize
\caption{ SRCC Comparison of Cross-Dataset Validation}
\fontsize{10pt}{13pt}\selectfont%
\begin{center}
\resizebox{1\textwidth}{!}{
\begin{tabular}{c|ccc|ccc||ccc|ccc|c}
\toprule[1.5pt]
Train & \multicolumn{3}{c|}{LIVE-C} & \multicolumn{3}{c||}{TID2013} & \multicolumn{3}{c|}{KADID-10K} &\multicolumn{3}{c|}{KonIQ-10K} &\multirow{2}{*}{Average}  \\
\cline{1-13}
Test  & TID2013 & KADID-10K & KonIQ-10K & LIVE-C & KADID-10K & KonIQ-10K & LIVE-C & TID2013 & KonIQ-10K& LIVE-C &  TID2013 & KADID-10K \\
\toprule[1.5pt]
DBCNN\cite{zhang2018blind} & 0.385 & 0.433 & 0.645 & 0.319 &0.558  &0.388&0.389 &0.658 &0.476 &0.735 & 0.361 & 0.484 & 0.486 \\
DREAM\cite{wang2023blind} & 0.344 & 0.398 & 0.709 &0.336 &0.570&0.448 &0.523 &0.690 &0.576 &0.778 & 0.422 & 0.505& 0.525    \\
MANIQA\cite{yang2022maniqa} & 0.379 & 0.386 & 0.519 &0.120 &0.529&0.320 &\textbf{0.654} &0.702 & \textbf{0.615} &0.825 & 0.442 & 0.576& 0.506 \\
GraphIQA\cite{sun2023graphiqa} & 0.397  & 0.478  & 0.733 & 0.396 &0.640 &0.533 &0.422 &0.682 & 0.545 & 0.663 &0.291&0.500 & 0.523  \\
TReS\cite{golestaneh2022no} & 0.361 & 0.418 & 0.750 & 0.362 & 0.591 &0.478 &0.537 &0.704& 0.581&0.764 &0.391 &0.483 & 0.535 \\
CLIP-IQA$^{+}$\cite{wang2023exploring} & 0.506 & 0.510 & 0.518 & 0.631 & 0.680 &0.517 &0.545 &0.610& 0.452&0.689 &0.474 &0.571& 0.559 \\
\midrule[0.5pt]
Ours & \textbf{0.556} & \textbf{0.627}  & \textbf{0.757} & \textbf{0.632} &\textbf{0.781} &\textbf{0.538} &0.628 &\textbf{0.711} & 0.575 &\textbf{0.836} &\textbf{0.566} &\textbf{0.650} &\textbf{0.655}\\
\toprule[1.5pt]
\end{tabular}}
\end{center}
\label{tab:1}
\vspace{-5pt}
\end{table*}

\begin{table*}[!tp]
\setlength{\abovecaptionskip}{-0.2cm}
\vspace{-0.02cm}
\normalsize
\caption{Comparison of Cross-Distortions on KADID-10K}
\fontsize{10pt}{13pt}\selectfont%
\begin{center}
\resizebox{1\textwidth}{!}{
    \begin{tabular}{c|ccccccccc}
    \toprule[1.5pt]
    Methods  & others$\rightarrow$ \text{type1} & others$\rightarrow$ \text{type2} & others$\rightarrow$ \text{type3} & others$\rightarrow$ \text{type4} & others$\rightarrow$ \text{type5} & others$\rightarrow$ \text{type6} & others$\rightarrow$ \text{type7} & others$\rightarrow$ \text{type8}& Average \\
    \toprule[1.5pt]
    DBCNN\cite{zhang2018blind} & 0.854/0.772 & 0.228/0.141
     & 0.929/0.950 & 0.887/\textbf{0.897} &\textbf{0.795}/0.863  & 0.510/0.462 &0.869/0.828 &0.673/0.655 & 0.718/0.696 \\
    DREAM\cite{wang2023blind} & 0.808/0.702 & 0.549/0.548
     & 0.941/0.953 & 0.891/0.862 &0.747/\textbf{0.889}  & 0.574/0.596 &\textbf{0.915}/0.893 &0.560/0.562 & 0.748/0.751    \\
    MANIQA\cite{yang2022maniqa} & 0.844/0.809 & 0.490/0.496
     & 0.923/0.950 & 0.817/0.810 & 0.584/0.741  & 0.498/0.587 &0.855/0.823 &0.413/0.403 & 0.678/0.702 \\
    GraphIQA\cite{sun2023graphiqa} & 0.517/0.510  & 0.418/0.359  & 0.868/0.900 & 0.857/0.822 &0.693/0.814 &0.654/0.634 &0.900/0.890 &0.643/0.633 & 0.694/0.695 \\
    TReS\cite{golestaneh2022no} & 0.637/0.550 & 0.503/0.509 & \textbf{0.948/0.963} & \textbf{0.906}/0.871 & 0.726/0.880 &0.553/0.549 &0.909/0.899 &0.513/0.533& 0.712/0.719 \\
    CLIP-IQA$^{+}$\cite{wang2023exploring} &0.783/0.755 & 0.364/0.355 & 0.817/0.900 & 0.748/0.746 & 0.510/0.650 &0.609/0.646 &0.792/0.757 &0.256/0.257& 0.610/0.633 \\
    \midrule[0.5pt]
    Ours & \textbf{0.925/0.936} & \textbf{0.646/0.649}  & 0.902/0.953 & 0.867/0.855 &0.755/0.887 &\textbf{0.734/0.751} &0.906/\textbf{0.900} &\textbf{0.684/0.657}  &\textbf{0.802/0.824} \\
    \toprule[1.5pt]
    \end{tabular}
}
\\
\footnotesize{'xxx/xxx': 'SRCC/PLCC'; type1-type8: blurs, color distortion, compression, noise, brightness changes, spatial distortions, sharpness, contrast.}
\end{center}
\label{tab:2}
\vspace{-5pt}
\end{table*}

\begin{table*}[!tp]
\caption{Performance Comparison with SOTA Methods on Benchmark Datasets}
\fontsize{10pt}{15pt}\selectfont%
\centering
\resizebox{1\textwidth}{!}{
\begin{tabular}{c|cc|cc|cc|cc||cc|cc|cc|cc}
\toprule
\multirow{2}{*}{Methods} & \multicolumn{2}{c|}{KADID-10K} & \multicolumn{2}{c|}{TID2013} & \multicolumn{2}{c|}{CSIQ} & \multicolumn{2}{c||}{LIVE-MD} & \multicolumn{2}{c|}{LIVE-C} & \multicolumn{2}{c|}{KonIQ-10K}& \multicolumn{2}{c|}{SPAQ}& \multicolumn{2}{c}{FLIVE} \\
\cline{2-17}
& SRCC & PLCC & SRCC & PLCC  & SRCC & PLCC  & SRCC & PLCC & SRCC & PLCC & SRCC & PLCC  & SRCC & PLCC  & SRCC & PLCC             \\
\toprule
MetaIQA\cite{zhu2020metaiqa} & 0.773 & 0.779 & 0.794 & 0.808 & 0.803 & 0.783 & 0.935 & 0.827 &0.843 & 0.862 &0.853 & 0.872 & 0.901 &0.909 &0.530 &0.618\\
DBCNN\cite{zhang2018blind} & \underline{\textbf{0.900}} &\underline{\textbf{0.909}}& \underline{\textbf{0.897}} & \underline{\textbf{0.915}} & 0.904 & 0.909 & \underline{\textbf{0.950}} & 0.933 &0.749 &0.758 &0.906 &0.915 &0.897 &0.905 &0.543 &0.617   \\
HyperIQA\cite{Su_2020_CVPR} & 0.852 & 0.845 & 0.840 & 0.858 & 0.923 & 0.942 & 0.929 & 0.936 &0.855 & 0.871 &0.906 &0.917 & \underline{\textbf{0.911}}& 0.915 & 0.544&0.602  \\
TRIQ*\cite{you2021transformer} & 0.850 & 0.855 & 0.846 & 0.858 & 0.825 & 0.838 & - & -  &0.845&0.861 &0.892&0.901 &- &- &0.541&0.581\\
MUSIQ*\cite{ke2021musiq} & 0.875 & 0.872 & 0.773 & 0.815 & 0.871 &0.893  & - & - & 0.702&0.746 & \underline{\textbf{0.916}} & \textbf{0.928} & \textbf{0.918 }& \underline{\textbf{0.921}} &\underline{\textbf{0.566}} & \underline{\textbf{0.661}} \\
TReS\cite{golestaneh2022no} & 0.859 & 0.858 & 0.862 & 0.889 & 0.902 & 0.908 & 0.930 & 0.932 & 0.840 & 0.842 & 0.896 & 0.905 & 0.908 & 0.915 &0.561 & 0.654 \\
DEIQT\cite{qin2023deiqt} & 0.850 & 0.857 & 0.870 & 0.893 & 0.916 & 0.926 & 0.936 & 0.925 & 0.872 & 0.872 &0.794 &0.827 & 0.880 & 0.893 & 0.428 &0.436  \\
GraphIQA\cite{sun2023graphiqa} & 0.886 & 0.893 & 0.844 & 0.871 & 0.918 & 0.925 & 0.830 & 0.870 & 0.809&0.821 &0.844&0.859 &0.883 & 0.893 &0.435 &0.530\\
DREAM\cite{wang2023blind} & 0.868 &0.867 & 0.869 & 0.893 & 0.935 & \underline{\textbf{0.953}} & 0.945 & \underline{\textbf{0.957}} &0.870 &0.865 & 0.894 &0.903 &0.905 &0.912 &0.556 &0.632   \\
MANIQA\cite{yang2022maniqa} &0.820 & 0.822 &0.490&0.499&0.826&0.855&0.484&0.486&0.710&0.701 &0.864 &0.878 &0.491 &0.481 &0.517 &0.577  \\
Re-IQA*\cite{saha2023re}  &0.872 &0.875 & 0.804&0.861 & \underline{\textbf{0.947}}& {\textbf{0.960}} &- &- & 0.840&0.854 &0.914&0.923 &\textbf{0.918}&\textbf{0.925} & \textbf{0.645} &\textbf{0.733} \\
LIQE*\cite{zhang2023blind} &\textbf{0.930} & \textbf{0.931} &-&- & 0.936& 0.939 &-&-&\underline{\textbf{0.904}}&\underline{\textbf{0.910}}&\textbf{0.919}&0.908&-&-&-&-\\
CLIP-IQA$^{+}$\cite{wang2023exploring} &0.726 & 0.717 &0.741&0.772 &0.770 &0.815 &0.856&0.898 &0.758&0.745&0.746&0.769&0.758&0.755 &0.382&0.394\\
\midrule
Ours &0.891 & 0.890 & \textbf{0.911} & \textbf{0.922} &\textbf{0.950}  & \textbf{0.960}& \textbf{0.959}& \textbf{0.961} & \textbf{0.914} & \textbf{0.914} & 0.906 & \underline{\textbf{0.923}} & 0.896 &0.898 & 0.551 & 0.664 \\
\bottomrule
\end{tabular}} \\
\footnotesize{* denotes the results borrowed from the corresponding paper.}
\label{tab:3}
\vspace{-10pt}
\end{table*}

\subsection{Quality Regression Layer}
After obtaining the final quality feature $\mathbf{T}^i_{qua}$ of $x^i$, we adopt an MLP as the score regression layer to transform the quality representation into a quality score, which is formulated as:
\begin{equation}
    \hat{y}^{i} = \operatorname{sigmoid}(\operatorname{MLP}_3(\mathbf{T}^i_{qua})),
    \label{eq:19}
    \end{equation}
where $\hat{y}^{i}$ is the predicted score, and the $\operatorname{sigmoid}$ function maps this score to the range $[0,1]$. The Mean Squared Error (MSE) loss is employed to minimize the difference between the predicted score and the GT score:
\begin{equation}
    \ell_{sco}^i=\left(\hat{y}^{i}-y^{i}\right)^{2}.
    \label{eq:20}
\end{equation}

As an end-to-end method, we utilize a joint loss function to optimize training. To emulate the human learning process, which progresses from easy to hard, we implement a gradual weighting learning method\cite{pan2023pmt,su2023distortion} as:
\begin{equation}
    \ell=\frac{1}{B}\sum_{i=1}^B(\frac{e}{E}\ell_{sco}^i + (1-\frac{e}{E}) \lambda_3(\ell_{gen}^i+\ell_{c}^i)),
    \label{eq:21}
\end{equation}
where $B$ denotes the batch size, and $\lambda_3$ is a hyper-parameter to balance the scale difference between $\ell_{sco}^i$, $\ell_{gen}^i$ ,and $\ell_{c}^i$. Here, $e$ represents the current training epoch, and $E$ is the total number of epochs.

\section{Experiments}
In this section, we first describe the experimental setups. We then conduct cross-dataset and cross-distortion experiments to demonstrate the strong generalization capability of our method. Next, we compare our method with several SOTA BIQA methods. Finally, the ablation study primarily verifies that our method does not require well-designed prompts.
\subsection{Experimental Setups} 
\textbf{\emph{Datasets and Evaluation Metrics}}. We conduct experiments on eight IQA datasets: Kadid-10K\cite{lin2019kadid}, TID2013\cite{ponomarenko2013color}, LIVE-MD\cite{jayaraman2012objective}, and CSIQ\cite{larson2010most} for synthetic distortions, and LIVE-C\cite{ghadiyaram2015massive}, SPAQ\cite{ying2020patches}, KonIQ-10K\cite{8968750}, and FLIVE\cite{ying2020patches} for authentic distortions. Their details are displayed in Table 1. We use two widely adapted metrics, Spearman’s rank order correlation coefficient (SRCC) and Pearson’s linear correlation coefficient (PLCC), to measure the monotonicity and accuracy of predictions, respectively. Both metrics range from $\left[-1,1\right]$, where a higher SRCC indicates more accurate sample ranking, and a higher PLCC indicates prediction scores that better align with the GT subjective scores.

\textbf{\emph{Implementation Details}}. We implemented our model in Pytorch, using an NVIDIA GeForce GTX 3090 GPU for all experiments. The text encoder and ViT-B/32 visual encoder from the pre-trained CLIP framework were employed to extract text and visual features. For synthetic distortion datasets, we randomly split images according to reference images with an 8:2 ratio for training and testing. For authentic distortion datasets, the same 8:2 split was used. To match the input size required by ViT, images were randomly cropped to 224 × 224 and flipped with a probability of 0.5 during training. During testing, we randomly cropped the input images five times and averaged the scores from these crops to obtain the final prediction.
The Adam\cite{kingma2014adam} optimizer was adopted with a batch size of 64 during training. The learning rate was set to $1\times10^{-4}$ for network parameters and 0.01 for learnable prompts, decaying by a factor of 10 every 5 epochs. All datasets were trained for 60 epochs. By default, $\lambda_1$, $\lambda_2$, and $\lambda_3$ were set to $1$, $1$, and $0.01$, respectively. The number $m$ of learnable vectors was set to $5$. For datasets with fewer images, such as LIVE-C, LIVE-MD, TID2013, and CSIQ, we set $N$ to $10$, while for larger datasets, such as KonIQ-10K, KADID-10K, SPAQ, and FLIVE, we set $N$ to $15$. This process was repeated 10 times, with the median SRCC and PLCC values reported.

\begin{table*}[!tp]
\setlength{\abovecaptionskip}{5pt}
\vspace{-0.02cm}
\normalsize
\caption{ Performance Comparison of Variant Settings}
\fontsize{10pt}{13pt}\selectfont%
\centering
\resizebox{1\textwidth}{!}{

\begin{tabular}{ccc|cc|cc|c|c}
\toprule[1.5pt]
\multicolumn{3}{c|}{Settings} & \multicolumn{2}{c|}{KADID-10K} & \multicolumn{2}{c|}{KonIQ-10K} &KADID-10K $\rightarrow$ \text{LIVE-C} & KonIQ-10K $\rightarrow$ \text{TID2013}  \\
\midrule[0.5pt]
Templates  & Regression Task & Proxy Tasks & SRCC & PLCC & SRCC & PLCC & SRCC & SRCC  \\
\toprule[1.5pt]
\multirow{2}{*}{\textit{“photo / photo”}} & $\checkmark$ & - & 0.855 & 0.862 & 0.905  & 0.922 &0.612 &0.533  \\
&$\checkmark$ & $\checkmark$ & 0.868 & 0.868 & 0.906 & 0.923 & 0.628 & 0.566   \\
\cline{2-9}
\textit{“image / image”}& $\checkmark$ & $\checkmark$ & 0.878 & 0.883 & 0.908 & 0.919 &0.615 &0.564 \\
\textit{“bad photo / good photo”}& $\checkmark$ & $\checkmark$ & 0.844 & 0.848 & 0.891 & 0.912 &0.618 &0.564 \\
\textit{“low quality / high quality”} & $\checkmark$ & $\checkmark$ & 0.849 & 0.855 & 0.908 & 0.928 &0.619 &0.564 \\
\toprule[1.5pt]
\end{tabular}}

\label{tab:4}
\vspace{-20pt}
\end{table*}

\subsection{Performance Comparison with SOTA Methods}
\textbf{\emph{Generalization Performance Comparison}}. To evaluate the generalization performance of our method, we conducted twelve cross-dataset experiments, covering both synthetic-to-authentic and authentic-to-synthetic scenarios. The results are presented in Table 2, with the best results highlighted in boldface. Except for the cases of training on KADID-10K and testing on LIVE-C and KonIQ-10K, our method outperformed all other methods in cross-dataset experiments. Notably, only our method achieved an average SRCC above 0.65, while others remained below 0.6, demonstrating that our approach is less dataset-biased. Additionally, according to the distortion types in KADID-10K, we divided it into eight groups and followed a leave-one-out protocol for cross-distortion experiments. The results are reported in Table 3. Our method achieved the best performance in four cases, with average SRCC and PLCC values exceeding 0.8, a threshold not met by other methods.  

From Tables 2 and 3, we observe several key insights. First, methods like DREAM\cite{wang2023blind}, CLIP-IQA$^{+}$\cite{golestaneh2022no}, and MANIQA\cite{yang2022maniqa}, which optimize parameters by directly regressing predicted scores, struggle to maintain strong performance in cross-dataset and cross-distortion scenarios. Second, methods that use distortion types and levels classification tasks for pre-training, such as DBCNN\cite{zhang2018blind}, and GraphIQA\cite{sun2023graphiqa}, only achieve competitive performances when both training and testing datasets contain either synthetic or authentic distortions. These methods perform poorly when test distortions, such as color and spatial distortions, differ significantly from training distortions. Third, methods like TReS\cite{golestaneh2022no}, which introduce dataset-specific proxy tasks for optimization, also fail in most cross-dataset and cross-distortion scenarios. These observations validate the issues highlighted in Section 1. In contrast, our method mimics the perception mechanism of the HVS by employing CLIP and versatile proxy tasks to progressively evaluate image quality. This method adapts the general judgment of image quality to specific datasets or distortions, leading to strong generalization ability.

\textbf{\emph{Overall Performance Comparison}}. Thirteen learning-based methods\cite{zhu2020metaiqa,sun2023graphiqa,wang2023blind,bosse2017deep,Su_2020_CVPR,ke2021musiq,you2021transformer,golestaneh2022no,qin2023deiqt,zhang2018blind,saha2023re,zhang2023blind,wang2023exploring} were chosen for comparison on the benchmark datasets. To ensure fair competition, we fixed the training and testing data for each dataset. The quantitative results of different methods are listed in Table 4, with the best results highlighted in bold and the second-best results in bold and underlined. Our method clearly outperforms all other methods on the small-sized IQA datasets TID2013, CSIQ, LIVE-MD, and LIVE-C. On the larger IQA datasets, our method also achieves competitive performance. We attribute this to the general quality metrics derived from CLIP and versatile tasks, which compensate for limited data in smaller IQA datasets. As the data scale increases, the learned quality metrics become more general, allowing the model to avoid over-fitting and dataset bias.

\subsection{Ablation Experiments}
To validate the effectiveness of proposed proxy tasks and the insensitivity of our method to templates, we conducted a set of ablation experiments. The results are reported in Table 5.

\textbf{\emph{Effectiveness of Proxy Tasks}}. As shown in Table 5, using the prompt template $[P^1]_1[P^1]_2\dots[P^1]_m[photo]$ and $[P^2]_1[P^2]_2\dots[P^2]_m[photo]$, we observes several patterns. First, when optimizing our framework solely through quality score regression, the performance on a single dataset did not change significantly. For instance, on the KonIQ-10K dataset, the SRCC without proxy tasks was 0.905, increasing only slightly to 0.906 with proxy tasks. Second, in cross-dataset experiments, proxy tasks play a crucial role; without them, performance decreased noticeably. These results confirm our initial hypothesis that training solely with regression tasks may result in over-fitting and dataset-biased models. By employing proxy tasks to evaluate image quality progressively, we effectively enhance our method’s generalization ability.

\textbf{\emph{Insensitivity to Templates}}.
As noted previously, we assert that our method is not sensitive to prompt templates and does not require meticulously designed templates. To verify this, we adopted the template settings from CLIP-IQA\cite{wang2023exploring}, obtaining various templates by modifying the last position of the prompt template in Eq. (1), as shown in Table 5. Although results on single-dataset experiments fluctuate, our method remains effective overall. Furthermore, in cross-dataset experiments, performance fluctuations are even less pronounced. Unlike CLIP-IQA \cite{wang2023exploring}, where significant template changes can lead to occasional failures, our method’s effectiveness remains consistent across different templates, demonstrating our method's insensitivity to templates.

\begin{figure*}
\center
\includegraphics[width=0.95\linewidth]{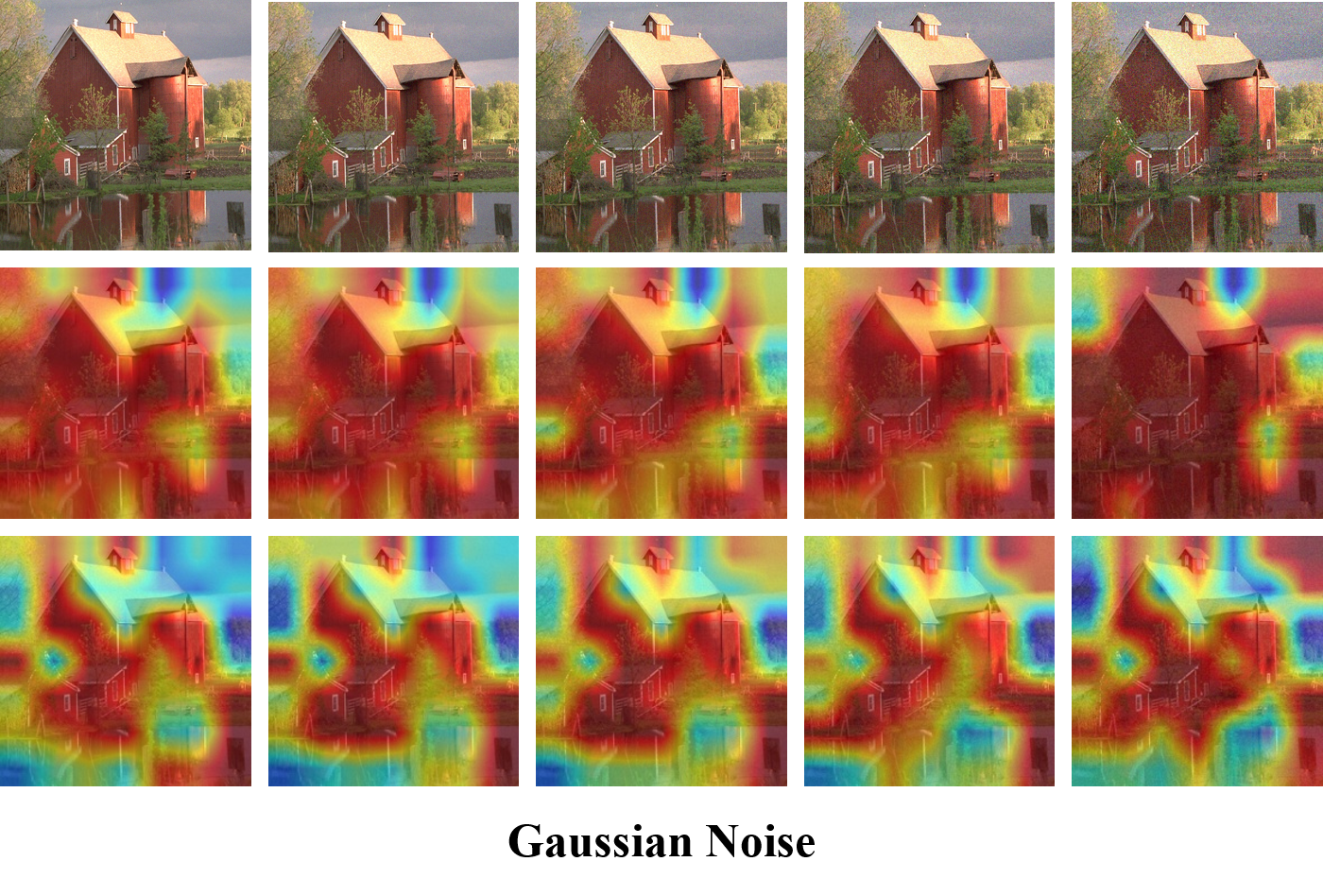}
 \setlength{\abovecaptionskip}{-5pt}
\caption{The distortion of this set of distorted images is Gaussian Noise, and the distortion levels increase from 1 to 5 across the columns, from the left to the right. From the first to the third row, original distorted images and visualizations of VEFs and ISFs are displayed. Zoom in for more details. }
\label{fig:5}
\vspace{-20pt}
\end{figure*}

\subsection{Visualization}

In this section, we use GradCAM\cite{selvaraju2017grad} to visualize image-specific features (ISFs) and visual experience features (VEFs) of testing examples on the TID2013. As shown in Figures 5, 6, and 7, there are three sets of distorted images and their corresponding visualizations of ISFs and VEFs. In each set, the original distorted images are listed in the first row, and the visualizations of VEFs and ISFs are displayed in the second and third rows, respectively. The distortion type is at the bottom, and the levels increase from 1 to 5 across the columns, from the left to the right. We can draw some observations from Figures 5 to 7.

First, although the distortion types of the first and second sets are different, their ISFs (the third row) pay attention to similar parts of images, focusing on the main body of the house. With the increasing distorted levels, the ISFs change slightly and still maintain the main body of the house. This indicates that the ISFs are invariant across distortions, which can be used to recognize the image contents.

\begin{figure*}[!t]
\center
\includegraphics[width=0.95\linewidth]{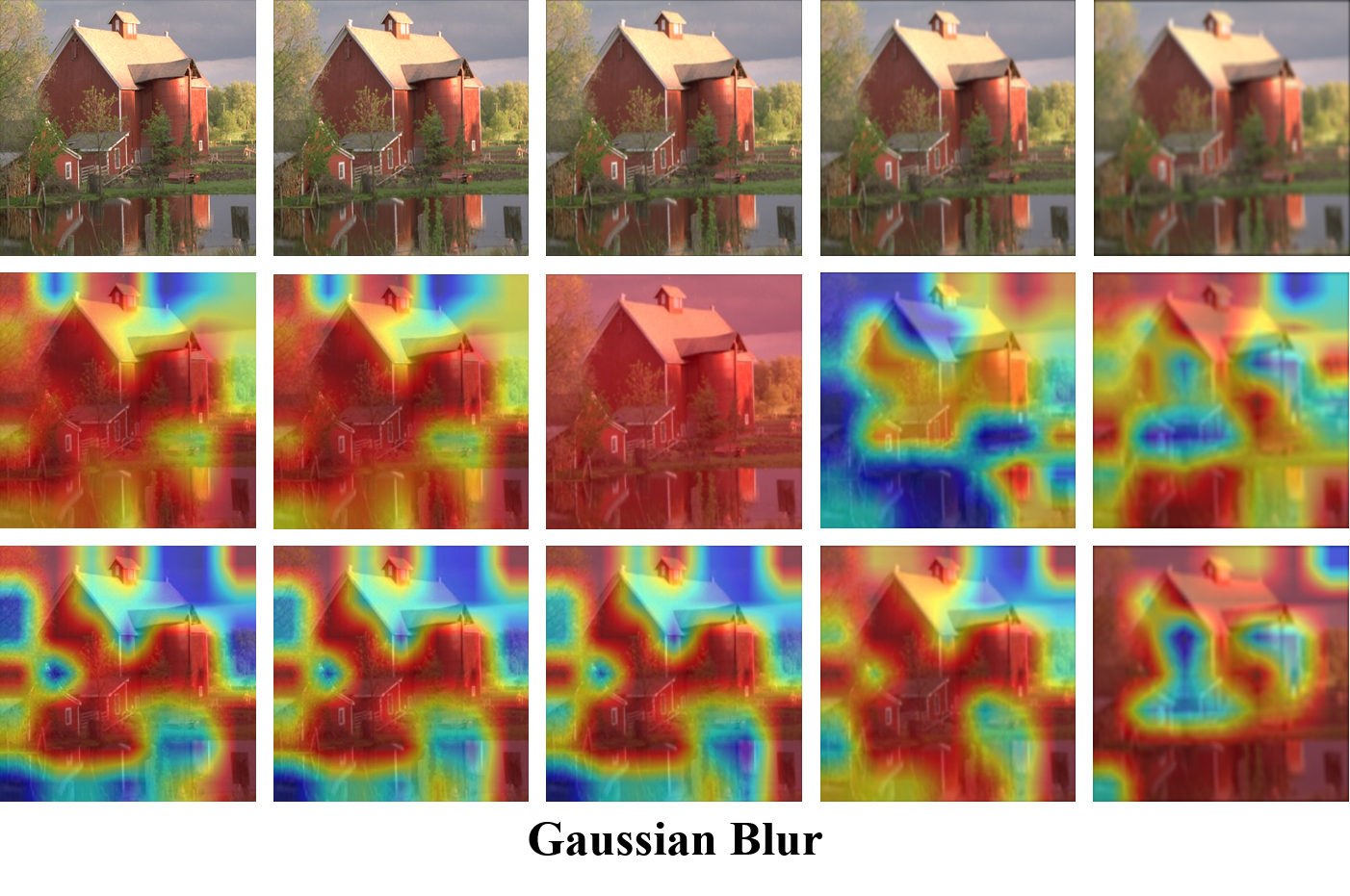}
 \setlength{\abovecaptionskip}{-10pt}
\caption{Compared to Figure 5, only the distortion type is changed. The distortion of this set of distorted images is Gaussian Blur, and the distortion levels increase from 1 to 5 across the columns, from the left to the right. From the first to the third row, original distorted images and visualizations of VEFs and ISFs are displayed. Zoom in for more details.}
\label{fig:6}
\vspace{-10pt}
\end{figure*}

\begin{figure*}[!t]
\center
\includegraphics[width=0.95\linewidth]{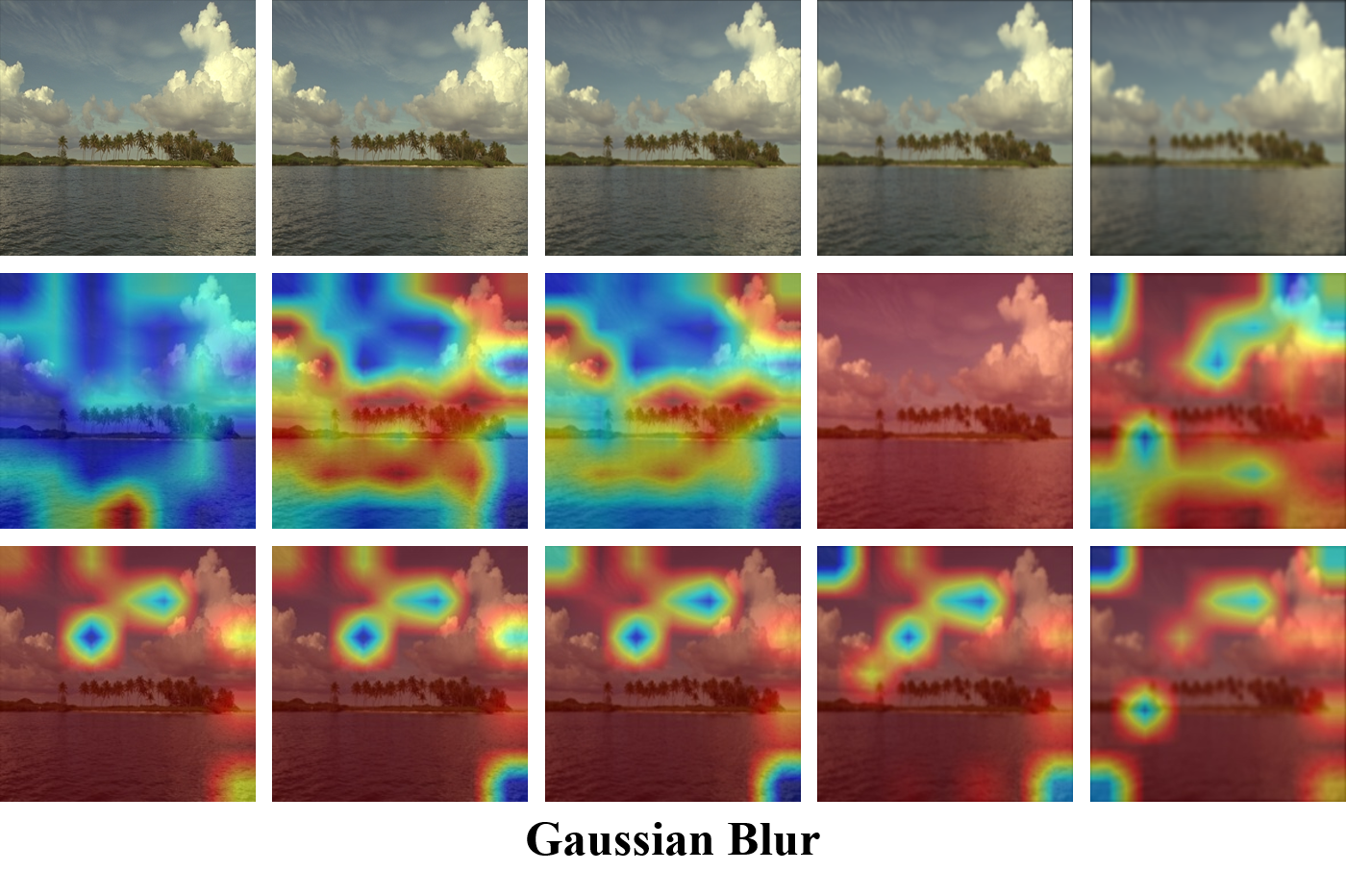}
 \setlength{\abovecaptionskip}{-10pt}
\caption{Compared to Figure 6, only the pristine image is changed. The distortion of this set of distorted images is Gaussian Blur, and the distortion levels increase from 1 to 5 across the columns, from the left to the right. From the first to the third row, original distorted images and visualizations of VEFs and ISFs are displayed. Zoom in for more details.}
\label{fig:7}
\vspace{-20pt}
\end{figure*}

Second, VEFs (second row) are changed across distortion types and levels. The VEFs mainly focus on regions of interest when the distortion level is low, such as the first and second columns of Figures 5 and 6, and the second and third columns of Figure 7. Although the distortion types of Figures 5 and 6 differ, the quality degeneration at the low distortion level is not obvious, leading to their similar visualization of VEFs (the first and second columns). With the level increasing, VEFs focus on the whole image or distorted regions of interest. These demonstrate that VEFs can represent the image degeneration caused by distortions. 

Third, the image contents and distortions affect image quality simultaneously, and considering them separately may lead to sub-optimal or biased results. The ground-truth (GT) quality scores of the most distorted images in Figures 5 and 6 are 0.4131 and 0.2821, respectively. This is because the reference image of Figures 5 and 6 contains lots of textures, which are less sensitive to Gaussian noise than Gaussian blur. Hence,  with the level increasing, the VEFs in Figure 5 change slightly, while the VEFs in Figure 5 change sharply. Compared to Figure 5, Figure 7 has the same distortion and a different pristine image. Due to the pristine image of Figure 7 having more flat areas than Figure 6, it shows less sensitivity to the Gaussian blur. The GT quality score of the most blurry image in Figure 7 is 0.325. When the distortion level is low, the VEFs pay attention to waves in the closer region, which is easier to find when the distortion happens. With increasing the level, the effects of the blur on trees and clouds with lots of textures in the farther area play a more important role in the image quality. The visualization of VEFs can catch the change, indicating that the VEFs are related to the distortion. Our method combines ISFs and VEFs into an end-to-end framework that simultaneously considers image contents and distortions to improve the generalization ability of the BIQA.

\section{Conclusion}
In this paper, we propose a novel CLIP-based BIQA method that leverages two proxy tasks and a regression task to progressively evaluate the image quality, mirroring the human learning process from easy to hard and the perception mechanism of the HVS. The proposed tasks are directly related to the BIQA task and simplify the complex regression task into easier classification tasks based on GT quality scores. Our method requires no additional annotations, as proxy labels are assigned based on GT quality scores. By integrating CoOp with a proxy task, we optimize learnable prompts, eliminating the need for meticulously designed templates. Thanks to the versatility of the proposed proxy tasks and the pre-trained CLIP, our method demonstrates strong generalization capability. A series of experimental results confirms the superiority of our method.

\bibliographystyle{IEEEtran}
\bibliography{ref}

@String(IJCV = {Int. J. Comput. Vis.})

@String(CVPR= {IEEE Conf. Comput. Vis. Pattern Recog.})

@String(ICIP = {IEEE Int. Conf. Image Process.})

@String(ICLR = {Int. Conf. Learn. Represent.})

@String(AAAI = {AAAI})

@String(IJCV  = {IJCV})

@String(CVPR  = {CVPR})

@String(ICIP  = {ICIP})

@String(ICLR  = {ICLR})

@article{madhusudana2022image,
  title={Image quality assessment using contrastive learning},
  author={Madhusudana, Pavan C and Birkbeck, Neil and Wang, Yilin and Adsumilli, Balu and Bovik, Alan C},
  journal={IEEE Transactions on Image Processing},
  volume={31},
  pages={4149--4161},
  year={2022},
  publisher={IEEE}
}

@ARTICLE{sun2023graphiqa,
  author={Sun, Simeng and Yu, Tao and Xu, Jiahua and Zhou, Wei and Chen, Zhibo},
  journal={IEEE Transactions on Multimedia}, 
  title={GraphIQA: Learning Distortion Graph Representations for Blind Image Quality Assessment}, 
  year={2023},
  volume={25},
  number={},
  pages={2912-2925},
  publisher={IEEE}
}

@article{zhang2018blind,
  title={Blind image quality assessment using a deep bilinear convolutional neural network},
  author={Zhang, Weixia and Ma, Kede and Yan, Jia and Deng, Dexiang and Wang, Zhou},
  journal={IEEE Transactions on Circuits and Systems for Video Technology},
  volume={30},
  number={1},
  pages={36--47},
  year={2020},
  publisher={IEEE}
}

@article{su2023distortion,
  title={From distortion manifold to perceptual quality: a data efficient blind image quality assessment approach},
  author={Su, Shaolin and Yan, Qingsen and Zhu, Yu and Sun, Jinqiu and Zhang, Yanning},
  journal={Pattern Recognition},
  volume={133},
  pages={109047},
  year={2023},
  publisher={Elsevier}
}

@article{golestaneh2016reduced,
  title={Reduced-reference quality assessment based on the entropy of DWT coefficients of locally weighted gradient magnitudes},
  author={Golestaneh, SeyedAlireza and Karam, Lina J},
  journal={IEEE Trans. Image Process.},
  volume={25},
  number={11},
  pages={5293--5303},
  month = {Nov.},
  year={2016},
  publisher={IEEE}
}

@article{rehman2012reduced,
  title={Reduced-reference image quality assessment by structural similarity estimation},
  author={Rehman, Abdul and Wang, Zhou},
  journal={IEEE Trans. Image Process.},
  volume={21},
  number={8},
  pages={3378--3389},
  year={2012},
  publisher={IEEE}
}

@inproceedings{ying2020patches,
  title={From patches to pictures (PaQ-2-PiQ): Mapping the perceptual space of picture quality},
  author={Ying, Zhenqiang and Niu, Haoran and Gupta, Praful and Mahajan, Dhruv and Ghadiyaram, Deepti and Bovik, Alan},
  booktitle={Proceedings of the IEEE/CVF Conference on Computer Vision and Pattern Recognition},
  pages={3575--3585},
  year={2020}
}

@inproceedings{lin2019kadid,
  title={KADID-10k: A large-scale artificially distorted IQA database},
  author={Lin, Hanhe and Hosu, Vlad and Saupe, Dietmar},
  booktitle={Proc. 11th Int. Conf. Qual. Multimedia Exper. (QoMEX)},
  pages={1--3},
  month = {Jun.},
  year={2019}
}

@inproceedings{ponomarenko2013color,
  title={Color image database TID2013: Peculiarities and preliminary results},
  author={Ponomarenko, Nikolay and Ieremeiev, Oleg and Lukin, Vladimir and Egiazarian, Karen and Jin, Lina and Astola, Jaakko and Vozel, Benoit and Chehdi, Kacem and Carli, Marco and Battisti, Federica and others},
  booktitle={Proc. Eur. Workshop Vis. Inf. Process. (EUVIP)},
  pages={106--111},
  month = {Jun.},
  year={2013}
}

@inproceedings{jayaraman2012objective,
  title={Objective quality assessment of multiply distorted images},
  author={Jayaraman, Dinesh and Mittal, Anish and Moorthy, Anush K and Bovik, Alan C},
  booktitle={Proc. 46th Asilomar Conf. Signals, Syst. Comput. (ASILOMAR)},
  pages={1693--1697},
  year={2013}
}

@inproceedings{zhang2012comprehensive,
  title={A comprehensive evaluation of full reference image quality assessment algorithms},
  author={Zhang, Lin and Zhang, Lei and Mou, Xuanqin and Zhang, David},
  booktitle={2012 19th IEEE International Conference on Image Processing},
  pages={1477--1480},
  year={2012},
  organization={IEEE}
}

@article{tang2018full,
  title={Full-reference image quality assessment by combining features in spatial and frequency domains},
  author={Tang, Zhisen and Zheng, Yuanlin and Gu, Ke and Liao, Kaiyang and Wang, Wei and Yu, Miaomiao},
  journal={IEEE Transactions on Broadcasting},
  volume={65},
  number={1},
  pages={138--151},
  year={2018},
  publisher={IEEE}
}

@article{larson2010most,
  title={Most apparent distortion: full-reference image quality assessment and the role of strategy},
  author={Larson, Eric Cooper and Chandler, Damon Michael},
  journal={J. Electron. Imag.},
  volume={19},
  number={1},
  pages={19--21},
  year={2010},
  publisher={International Society for Optics and Photonics}
}

@article{ghadiyaram2015massive,
  title={Massive online crowdsourced study of subjective and objective picture quality},
  author={Ghadiyaram, Deepti and Bovik, Alan C},
  journal={IEEE Trans. Image Process.},
  volume={25},
  number={1},
  pages={372--387},
  month = {Jan.},
  year={2016},
  publisher={IEEE}
}

@article{yao2022learning,
  title={Learning to assess image quality like an observer},
  author={Yao, Xiwen and Cao, Qinglong and Feng, Xiaoxu and Cheng, Gong and Han, Junwei},
  journal={IEEE Trans. Neural Netw. Learn. Syst.},
  volume={34},
  number={11},
  pages={8324--8336},
  year={2022},
  publisher={IEEE}
}

@inproceedings{you2021transformer,
  title={Transformer for image quality assessment},
  author={You, Junyong and Korhonen, Jari},
  booktitle={2021 IEEE International Conference on Image Processing (ICIP)},
  pages={1389--1393},
  year={2021},
  organization={IEEE}
}

@inproceedings{qin2023deiqt,
  title={Data-Efficient Image Quality Assessment with Attention-Panel Decoder},
  author={Guanyi Qin and Runze Hu and Yutao Liu and Xiawu Zheng and Haotian Liu and Xiu Li and Yan Zhang},
  booktitle={Proceedings of the AAAI Conference on Artificial Intelligence (AAAI)},
  year={2023}
}

@inproceedings{golestaneh2022no,
  title={No-reference image quality assessment via transformers, relative ranking, and self-consistency},
  author={Golestaneh, S Alireza and Dadsetan, Saba and Kitani, Kris M},
  booktitle={Proceedings of the IEEE/CVF Winter Conference on Applications of Computer Vision},
  pages={1220--1230},
  year={2022}
}

@inproceedings{yang2022maniqa,
  title={Maniqa: Multi-dimension attention network for no-reference image quality assessment},
  author={Yang, Sidi and Wu, Tianhe and Shi, Shuwei and Lao, Shanshan and Gong, Yuan and Cao, Mingdeng and Wang, Jiahao and Yang, Yujiu},
  booktitle=CVPR,
  pages={1191--1200},
  year={2022}
}

@article{kingma2014adam,
  author    = {Diederik P. Kingma and
               Jimmy Ba},
  title     = {Adam: {A} Method for Stochastic Optimization},
  year      = {2014},
  journal   = {arXiv:1412.6980},
  url       = {http://arxiv.org/abs/1412.6980},
  eprinttype = {arXiv},
  eprint    = {1412.6980},
  bibsource = {dblp computer science bibliography, https://dblp.org}
}

@ARTICLE{8968750,
  author={Hosu, Vlad and Lin, Hanhe and Sziranyi, Tamas and Saupe, Dietmar},
  journal={IEEE Trans. Image Process.}, 
  title={KonIQ-10k: An Ecologically Valid Database for Deep Learning of Blind Image Quality Assessment}, 
  year={2020},
  volume={29},
  number={},
  pages={4041-4056},
}

@inproceedings{fang2020perceptual,
  title={Perceptual quality assessment of smartphone photography},
  author={Fang, Yuming and Zhu, Hanwei and Zeng, Yan and Ma, Kede and Wang, Zhou},
  booktitle={Proceedings of the IEEE/CVF Conference on Computer Vision and Pattern Recognition},
  pages={3677--3686},
  year={2020}
}

@article{li2018has,
  title={Which has better visual quality: The clear blue sky or a blurry animal?},
  author={Li, Dingquan and Jiang, Tingting and Lin, Weisi and Jiang, Ming},
  journal={IEEE Trans. Multimedia},
  volume={21},
  number={5},
  pages={1221--1234},
  month = {May},
  year={2019},
  publisher={IEEE}
}

@inproceedings{pan2023pmt,
  title={PMT-IQA: progressive multi-task learning for blind image quality assessment},
  author={Pan, Qingyi and Guo, Ning and Qingge, Letu and Zhang, Jingyi and Yang, Pei},
  booktitle={Pacific Rim International Conference on Artificial Intelligence},
  pages={153--164},
  year={2023},
  organization={Springer}
}

@article{dosovitskiy2020vit,
  title={An Image is Worth 16x16 Words: Transformers for Image Recognition at Scale},
  author={Dosovitskiy, Alexey and Beyer, Lucas and Kolesnikov, Alexander and Weissenborn, Dirk and Zhai, Xiaohua and Unterthiner, Thomas and  Dehghani, Mostafa and Minderer, Matthias and Heigold, Georg and Gelly, Sylvain and Uszkoreit, Jakob and Houlsby, Neil},
  journal={ICLR},
  year={2021}
}

@inproceedings{kang2014convolutional,
  title={Convolutional neural networks for no-reference image quality assessment},
  author={Kang, Le and Ye, Peng and Li, Yi and Doermann, David},
  booktitle={Proc. IEEE Conf. Comput. Vis. Pattern Recogni. (CVPR)},
  pages={1733--1740},
  month = {Jun.},
  year={2014}
}

@inproceedings{ke2021musiq,
  title={Musiq: Multi-scale image quality transformer},
  author={Ke, Junjie and Wang, Qifei and Wang, Yilin and Milanfar, Peyman and Yang, Feng},
  booktitle={Proceedings of the IEEE/CVF International Conference on Computer Vision},
  pages={5148--5157},
  year={2021}
}

@inproceedings{he2016deep,
  title={Deep residual learning for image recognition},
  author={He, Kaiming and Zhang, Xiangyu and Ren, Shaoqing and Sun, Jian},
  booktitle={Proc. IEEE Conf. Comput. Vis. Pattern Recogni. (CVPR)},
  pages={770--778},
  month = {Jun.},
  year={2016}
}

@article{bosse2017deep,
  title={Deep neural networks for no-reference and full-reference image quality assessment},
  author={Bosse, Sebastian and Maniry, Dominique and M{\"u}ller, Klaus-Robert and Wiegand, Thomas and Samek, Wojciech},
  journal={IEEE Trans. Image Process.},
  volume={27},
  number={1},
  pages={206--219},
  month = {Jan.},
  year={2018},
  publisher={IEEE}
}

@article{chen2024topiq,
  title={Topiq: A top-down approach from semantics to distortions for image quality assessment},
  author={Chen, Chaofeng and Mo, Jiadi and Hou, Jingwen and Wu, Haoning and Liao, Liang and Sun, Wenxiu and Yan, Qiong and Lin, Weisi},
  journal={IEEE Trans. Image Process.},
  year={2024},
  publisher={IEEE}
}

@InProceedings{Su_2020_CVPR,
author = {Su, Shaolin and Yan, Qingsen and Zhu, Yu and Zhang, Cheng and Ge, Xin and Sun, Jinqiu and Zhang, Yanning},
title = {Blindly Assess Image Quality in the Wild Guided by a Self-Adaptive Hyper Network},
booktitle = {Proc. IEEE Conf. Comput. Vis. Pattern Recogni. (CVPR)},
month = {Jun.},
year = {2020}
}

@inproceedings{zhu2020metaiqa,
  title={MetaIQA: Deep meta-learning for no-reference image quality assessment},
  author={Zhu, Hancheng and Li, Leida and Wu, Jinjian and Dong, Weisheng and Shi, Guangming},
  booktitle={Proc. IEEE Conf. Comput. Vis. Pattern Recogni. (CVPR)},
  pages={14143--14152},
  month = {Jun.},
  year={2020}
}

@article{wang2025ppd,
  title={PPD-IQA: A Bottom-Up and Top-Down Combined Approach for Blind Image Quality Assessment via Prototype-Prompted Disentangling},
  author={Wang, Hui and Zhang, Zhongzhou and Yang, Ziyuan and Wang, Guangcheng and Zhang, Yi},
  journal={IEEE Transactions on Emerging Topics in Computational Intelligence},
  volume={10},
  number={1},
  pages={257--270},
  year={2025},
  publisher={IEEE}
}

@article{wang2026cpl,
  title={CPL-IQA: Blind image quality assessment via convolutional prototype learning},
  author={Wang, Hui and Wang, Guangcheng and Yang, Ziyuan and Lu, Zexin and Zhang, Yi},
  journal={Pattern Recognition},
  pages={114354},
  year={2026},
  publisher={Elsevier}
}

@article{wang2023blind,
  title={Blind Image Quality Assessment via Deep Response Feature Decomposition and Aggregation},
  author={Wang, Hui and Wang, Guangcheng and Xia, Wenjun and Yang, Ziyuan and Yu, Hui and Fang, Leyuan and Zhang, Yi},
  journal={IEEE Journal of Selected Topics in Signal Processing},
  year={2023},
  publisher={IEEE}
}

@article{summerfield2008neural,
  title={A neural representation of prior information during perceptual inference},
  author={Summerfield, Christopher and Koechlin, Etienne},
  journal={Neuron},
  volume={59},
  number={2},
  pages={336--347},
  year={2008},
  publisher={Elsevier}
}

@article{friston2003dynamic,
  title={Dynamic causal modelling},
  author={Friston, Karl J and Harrison, Lee and Penny, Will},
  journal={Neuroimage},
  volume={19},
  number={4},
  pages={1273--1302},
  year={2003},
  publisher={Elsevier}
}

@inproceedings{radford2021learning,
  title={Learning transferable visual models from natural language supervision},
  author={Radford, Alec and Kim, Jong Wook and Hallacy, Chris and Ramesh, Aditya and Goh, Gabriel and Agarwal, Sandhini and Sastry, Girish and Askell, Amanda and Mishkin, Pamela and Clark, Jack and others},
  booktitle=ICML,
  pages={8748--8763},
  year={2021},
  organization={PMLR}
}

@inproceedings{patashnik2021styleclip,
  title={Styleclip: Text-driven manipulation of stylegan imagery},
  author={Patashnik, Or and Wu, Zongze and Shechtman, Eli and Cohen-Or, Daniel and Lischinski, Dani},
  booktitle={Proceedings of the IEEE/CVF international conference on computer vision},
  pages={2085--2094},
  year={2021}
}

@inproceedings{selvaraju2017grad,
  title={Grad-cam: Visual explanations from deep networks via gradient-based localization},
  author={Selvaraju, Ramprasaath R and Cogswell, Michael and Das, Abhishek and Vedantam, Ramakrishna and Parikh, Devi and Batra, Dhruv},
  booktitle={Proceedings of the IEEE international conference on computer vision},
  pages={618--626},
  year={2017}
}

@inproceedings{yu2024sf,
  title={Sf-iqa: Quality and similarity integration for ai generated image quality assessment},
  author={Yu, Zihao and Guan, Fengbin and Lu, Yiting and Li, Xin and Chen, Zhibo},
  booktitle={Proceedings of the IEEE/CVF Conference on Computer Vision and Pattern Recognition Workshops},
  pages={6692--6701},
  year={2024}
}

@ARTICLE{zhou2022learning,
  author={Zhou, Kaiyang and Yang, Jingkang and Loy, Chen Change and Liu, Ziwei},
  title={Learning to prompt for vision-language models},
  journal= IJCV,
  volume={130},
  number={9},
  pages={2337--2348},
  year={2022},
  publisher={Springer}
}

@article{furst2022cloob,
  title={Cloob: Modern hopfield networks with infoloob outperform clip},
  author={F{\"u}rst, Andreas and Rumetshofer, Elisabeth and Lehner, Johannes and Tran, Viet T and Tang, Fei and Ramsauer, Hubert and Kreil, David and Kopp, Michael and Klambauer, G{\"u}nter and Bitto, Angela and others},
  journal={Advances in neural information processing systems},
  volume={35},
  pages={20450--20468},
  year={2022}
}

@inproceedings{lin2023match,
  title={Match, expand and improve: Unsupervised finetuning for zero-shot action recognition with language knowledge},
  author={Lin, Wei and Karlinsky, Leonid and Shvetsova, Nina and Possegger, Horst and Kozinski, Mateusz and Panda, Rameswar and Feris, Rogerio and Kuehne, Hilde and Bischof, Horst},
  booktitle={Proceedings of the IEEE/CVF International Conference on Computer Vision},
  pages={2851--2862},
  year={2023}
}

@article{yuan2021florence,
  title={Florence: A new foundation model for computer vision},
  author={Yuan, Lu and Chen, Dongdong and Chen, Yi-Ling and Codella, Noel and Dai, Xiyang and Gao, Jianfeng and Hu, Houdong and Huang, Xuedong and Li, Boxin and Li, Chunyuan and others},
  journal={arXiv preprint arXiv:2111.11432},
  year={2021}
}

@inproceedings{peng2024aigc,
  title={Aigc image quality assessment via image-prompt correspondence},
  author={Peng, Fei and Fu, Huiyuan and Ming, Anlong and Wang, Chuanming and Ma, Huadong and He, Shuai and Dou, Zifei and Chen, Shu},
  booktitle={Proceedings of the IEEE/CVF Conference on Computer Vision and Pattern Recognition Workshops},
  volume={6},
  year={2024}
}

@inproceedings{Gu2021OpenvocabularyOD,
  title={Open-vocabulary Object Detection via Vision and Language Knowledge Distillation},
  author={Xiuye Gu and Tsung-Yi Lin and Weicheng Kuo and Yin Cui},
  booktitle={International Conference on Learning Representations},
  year={2021},
}

@inproceedings{wang2023exploring,
  title={Exploring clip for assessing the look and feel of images},
  author={Wang, Jianyi and Chan, Kelvin CK and Loy, Chen Change},
  booktitle={Proceedings of the AAAI Conference on Artificial Intelligence},
  volume={37},
  number={2},
  pages={2555--2563},
  year={2023}
}

@inproceedings{zhang2023blind,
  title={Blind image quality assessment via vision-language correspondence: A multitask learning perspective},
  author={Zhang, Weixia and Zhai, Guangtao and Wei, Ying and Yang, Xiaokang and Ma, Kede},
  booktitle={Proceedings of the IEEE/CVF Conference on Computer Vision and Pattern Recognition},
  pages={14071--14081},
  year={2023}
}

@inproceedings{saha2023re,
  title={Re-IQA: Unsupervised Learning for Image Quality Assessment in the Wild},
  author={Saha, Avinab and Mishra, Sandeep and Bovik, Alan C},
  booktitle={Proceedings of the IEEE/CVF Conference on Computer Vision and Pattern Recognition},
  pages={5846--5855},
  year={2023}
}

\end{document}